%% file: 219-ICICT_2027.tex
\documentclass{svproc}
\usepackage{cmap}
\usepackage[T1]{fontenc}
\usepackage{lmodern}
\usepackage{amsmath,amssymb,graphicx,booktabs,array,tabularx,float,flafter,placeins}
\usepackage[hyphens]{url}

\usepackage[hidelinks]{hyperref}
\hypersetup{pdftitle={History-Conditioned Apple Firmness Prediction from Smart-Apple Sensor Records: A Comparison of Recurrent and Tabular Models},pdfauthor={Pascal Nsunba Kanuayi, Jean Frederic Isingizwe Nturambirwe, Clement Nthambazale Nyirenda},pdfsubject={ICICT 2027, Paper 219}}
\newcolumntype{Y}{>{\raggedright\arraybackslash}X}
\graphicspath{{figures/}}
\newcommand{\R}{\mathbb{R}}
\newcommand{\ind}{\mathbf{1}}
\begin{document}
\mainmatter
\title{History-Conditioned Apple Firmness Prediction from Smart-Apple Sensor Records: A Comparison of Recurrent and Tabular Models}
\titlerunning{History-Conditioned Apple Firmness Prediction}
\author{\mbox{Pascal Nsunba Kanuayi}\inst{1,3} \and
\mbox{Jean Frederic Isingizwe Nturambirwe}\inst{2} \and
\mbox{Clement Nthambazale Nyirenda}\inst{1,2}}
\authorrunning{P. Nsunba et al.}
\institute{Department of Computer Science, University of the Western Cape,\\Cape Town, South Africa\\\email{3963848@myuwc.ac.za}
\and eResearch Office, University of the Western Cape, Cape Town, South Africa\\\email{fisingizwe@uwc.ac.za, cnyirenda@uwc.ac.za}
\and African-German Centre for Sustainable and Resilient Food Systems and Applied Agricultural and Food Data Science (UKUDLA), University of the Western Cape, Cape Town, South Africa}

\maketitle
\pagestyle{empty}\thispagestyle{empty}
\begin{abstract}
Integrating environmental sensing with apple-quality prediction requires a reproducible connection between recorded histories, specified future environmental conditions and independently measured quality responses. This paper presents and evaluates a history-conditioned firmness workflow that combines smart-apple sensor prefixes, a requested horizon and declared future temperature and relative humidity. Seventeen laboratory assessment conditions, each comprising one hundred and eighty firmness readings, are allocated to twelve training and five test conditions. Four forward validation folds confine scaling, candidate selection and forecast-error calibration to training data. LSTM, GRU and eight tabular comparators predict condition-mean firmness in the laboratory-reported unit, kg. Training-only validation selects OLS, with test MAE of 0.1373 kg. Ridge gives the lowest observed test MAE, 0.1166 kg; GRU and LSTM give 0.1430 and 0.1636 kg. All ten nominal 95\% model-based prediction intervals cover the five test means, with mean widths of 0.570--0.861 kg. Paired group comparisons and seeded future-humidity simulations extend the evaluation beyond aggregate error. The experiment uses two observed prefixes as shared room context and provides a retrospective within-study model comparison. Its contribution is an executable integration and condition-level evaluation of firmness prediction, with explicit separation of measurements, simulated future conditions, interval confidence and acceptability probability.
\end{abstract}
\input{sections/introduction}
\input{sections/data}
\input{sections/method}
\input{sections/results}
\input{sections/discussion}
\section*{Acknowledgement}
This work is based on research supported in part by the National Research Foundation of South Africa (Ref. No. SRUG22051310444). The opinions, findings, conclusions, or recommendations expressed are those of the author(s) alone, and the NRF accepts no liability whatsoever in this regard.

This study was funded within the framework of the UKUDLA project, which is funded by the Federal Foreign Office (AA), the Federal Ministry of Research, Technology and Space (BMFTR), the Federal Ministry of Agriculture, Food and Regional Identity (BMLEH/BLE), and the German Academic Exchange Service (DAAD).

OpenAI Codex assisted with grammar and language editing and improving readability and flow. The authors retain responsibility for the final manuscript.
\clearpage
\label{sec:references-start}
\bibliographystyle{spmpsci}
\bibliography{references}
\end{document}

%% file: sections/introduction.tex
\section{Introduction}
A quality-prediction service connects recorded storage conditions with a future decision: what firmness is expected after a requested number of additional days under specified environmental conditions? Apple-quality studies support regression from quality attributes and storage conditions \cite{zhang2022applequality}; digital-twin research motivates retaining thermal context as conditions change \cite{zhang2026dynamic}. The present response is independently measured laboratory condition-mean firmness in kg.

Our previous work reports the smart-apple sensing platform, field acquisition and model-readiness framework \cite{nsunba2026sacair}. This paper presents the subsequent machine-learning (ML) integration: preparing complete laboratory conditions, fitting history-conditioned models, calibrating forecast intervals and producing predictions with saved models. Long short-term memory (LSTM) and gated recurrent unit (GRU) models are compared with eight tabular models using a common condition split, point errors, prediction intervals and paired protocol contrasts.

LSTM and GRU provide alternative gated sequence encoders \cite{hochreiter1997lstm,cho2014gru}. Masks and elapsed intervals represent incomplete time series \cite{che2018missing}; here they enter standard recurrent layers explicitly. Forward evaluation preserves time order \cite{bergmeir2012timeseries}, and training-only candidate selection preserves the test set's scoring role \cite{cawley2010overfitting}. Forecast intervals complement point estimates through coverage and width \cite{chatfield1993intervals,khosravi2011intervals}.

The aim is to evaluate history-conditioned prediction of fruit firmness measured by standard laboratory techniques, using previous sensor observations, a requested number of additional days and specified future environmental conditions. The objectives are to prepare traceable sensor and laboratory inputs, compare recurrent and tabular models under a common temporal partition, and assess prediction errors, interval coverage and protocol contrasts. The retrospective evaluation uses two observed sensor prefixes as shared room context and seventeen condition-level responses, with an assessment condition as the held-out unit.

%% file: sections/data.tex
\section{Data and Experimental Design}\label{sec:data}
\subsection{Response and Shared Environmental History}
Laboratory observations are independently measured quality indicators from apples sampled in the monitored cold room. Control storage was $-0.5^{\circ}$C; both groups' retail storage was $20^{\circ}$C. The Treatment programme (10--26 June) comprises thirty intervals; twenty-two controller-setpoint intervals span $-0.5$--$25^{\circ}$C and total 29.5~h including baseline/recovery.

Firmness was measured using a Fruit Texture Analyzer (FTA~20; G\"uss, Strand, South Africa), with an 11.1~mm compression probe. Peel was removed with a potato peeler; the source describes its thickness as $\pm$1~mm thick. Blush- and un-blushed-side readings were averaged. The laboratory-reported unit remains kg.

The seventeen conditions comprise nine replicates of ten fruit, each with two side readings: one hundred and eighty readings per condition and three thousand and sixty overall. Equation~\eqref{eq:mean} defines the condition-mean response:
\begin{equation}
F_b=\frac{1}{180}\sum_{r=1}^{9}\sum_{j=1}^{10}\sum_{s=1}^{2}F_{brjs},
\label{eq:mean}
\end{equation}
where $F_{brjs}$ is side $s$ of fruit position $j$ in replicate $r$ of condition $b$. These cross-sectional condition means supply seventeen prediction targets.

The deduplicated transport/acquisition and cold-room archive contains thirty-six thousand one hundred and eighty-eight environmental observations. Observed five-minute Coordinated Universal Time (UTC) bins average calibrated temperature within source-channel, then equally across available channels; valid calibrated relative humidity (RH; 0--100\%) is averaged separately likewise. Bin timestamps retain the latest contributing observation; empty bins remain gaps. The final origin contains six hundred and fifty observed bins. Source records, channel identities and processed histories are retained.

\subsection{Partition, Dates and Forecast Origins}
Ordered by assessment date then Control/Treatment, the final five non-arrival conditions form testing; twelve form training (70.6\%/29.4\%), with two thousand one hundred and sixty training readings and nine hundred test readings. Each condition's repeats stay together. Training includes arrival (27 May 2026) and both groups on 8 June, 6, 8, 10 and 13 July. On 15 July, Control is training and Treatment is test; both groups on 17 and 20 July are test, giving two fully held-out pairs after the shared boundary.

Let $t_b$ be the last sensor timestamp on a date preceding assessment $d_b$, and $d_0=$27 May. Equation~\eqref{eq:calendar} defines the requested horizon and origin age as integer calendar-day differences:
\begin{equation}
 h_b=\operatorname{date}(d_b)-\operatorname{date}(t_b),\qquad
 a_b=\operatorname{date}(t_b)-d_0.
\label{eq:calendar}
\end{equation}
Arrival uses the prefix ending on 25 May ($a_b=-2$, $h_b=2$). Later assessments reuse the prefix ending at 12:46:32.901 UTC on 6 June ($a_b=10$). Control and Treatment share this room-level history at matched assessment dates; the protocol indicator labels group membership. Test horizons are 39, 41 and 44 days. The source's label for retail day twelve remains attached to 20 July, which is 14 calendar days after retail entry on 6 July.

Post-origin laboratory training responses estimate model parameters; the historical origin delimits environmental inputs. Weekly predictions use $7,14,\ldots,49$; scoring uses actual assessment dates.

%% file: sections/method.tex
\section{Integrated Prediction Method}\label{sec:method}
\subsection{Inputs, Layers and Training}
For observed bin $k$ of prefix $b$, Equation~\eqref{eq:sequence} defines the recurrent input:
\begin{equation}
x_{bk}=\left[m_T\bar T_{bk}/4,\ m_H(\overline{RH}_{bk}-90)/5,\ m_T,m_H,\Delta t_{bk}/86400\right].
\label{eq:sequence}
\end{equation}
Masks $m_T,m_H$ indicate available temperature/RH; an unavailable mean uses a zero placeholder with zero mask. $\Delta t_{bk}$ is elapsed seconds since the previous observed bin, zero at the first. Fixed temperature/RH widths of 4~$^{\circ}$C and five percentage points, and a 120-day coordinate scale, follow the reference apple setting in \cite[Table~1]{zhang2026dynamic}; out-of-range values retain their signed magnitude. Equation~\eqref{eq:forecast-inputs} defines the five forecast inputs:
\begin{equation}
 u_b=[a_b/120,\ h_b/120,\ T_b^u/4,\ (RH_b^u-90)/5,\ I_b],
\label{eq:forecast-inputs}
\end{equation}
where $T_b^u,RH_b^u$ are declared future conditions and $I_b=1$ for Treatment, zero for Control/Arrival. The primary scenario retains the original target-stage reference temperature and median calibrated prefix RH. Final-prefix RH minimum, median and maximum are 37.581\%, 70.517\% and 92.233\%; endpoints define sensitivity scenarios because laboratory RH was unmeasured. Each forecast retains its original reference-scenario temperature.

\begin{figure}[H]\centering
\includegraphics[width=\textwidth]{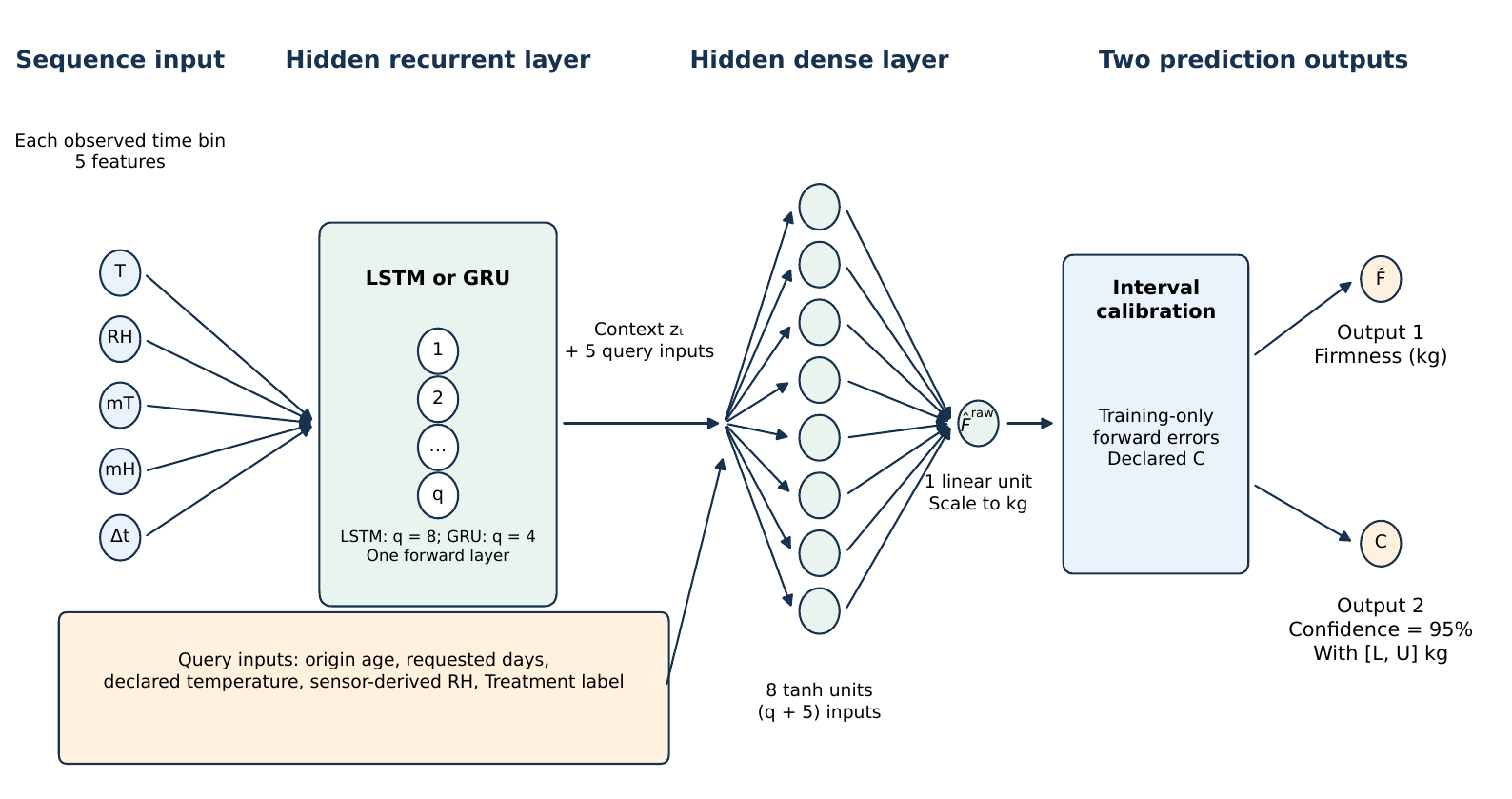}
\caption{Firmness prediction from recorded histories and forecast inputs. The diagram's ``query inputs'' denote the five coordinates in Eq.~\eqref{eq:forecast-inputs}. Training errors calibrate the firmness interval; confidence is its specified nominal level.}
\label{fig:architecture}
\end{figure}

The single forward LSTM/GRU layer encodes the complete observed sequence into $z_b\in\R^q$. Forecast-input coordinates and firmness are standardized using fitting-subset means and population standard deviations (SDs), recomputed inside every fold. An input-coordinate SD below $10^{-6}$, or a constant-response SD, uses one. Equation~\eqref{eq:head} maps the concatenated state and forecast inputs through eight hyperbolic-tangent (tanh) units and one linear readout:
\begin{equation}
 v_b=\tanh(W_1[z_b;u'_b]+b_1),\qquad
 \widehat F_b^{\rm raw}=\mu_F+s_F(w_2^\top v_b+b_2).
\label{eq:head}
\end{equation}
Here $u'_b$ is the standardized forecast vector, $W_1\in\R^{8\times(q+5)}$, $b_1,w_2\in\R^8$, $b_2\in\R$, and training-response $\mu_F,s_F$ return predictions to kg (Fig.~\ref{fig:architecture}).

\FloatBarrier

Recurrent fitting gives conditions equal weight in standardized mean squared error. Adaptive moment estimation (Adam) \cite{kingma2015adam} uses learning rate 0.01, weight decay 0.001 and one hundred and twenty epochs. Data-loss gradients are clipped to norm one before optimizer weight decay \cite{pascanu2013difficulty}. Seed 1729 fixes deterministic central processing unit (CPU) execution. From four- and eight-state candidates, the selected eight-state LSTM and four-state GRU contain six hundred and one and two hundred and twenty-one trainable parameters, respectively.

Tabular models receive twelve coordinates: temperature/RH means, population SDs and last values, observed span and the five forecast inputs. The mean ignores covariates. Other comparators are ordinary least squares (OLS), ridge, partial least squares (PLS), elastic net, radial basis function (RBF) support vector regression (SVR), Gaussian process (GP) regression and a constrained forest, representing linear, latent-variable, shrinkage and nonlinear regression \cite{wold2001pls,zou2005elasticnet,smola2004svr,rasmussen2006gpml,breiman2001randomforests}. Candidate settings are ridge penalties $\{0.1,1,10\}$; PLS components $\{1,2\}$; elastic-net penalties $\{0.01,0.1\}$ with L1 ratio 0.5; SVR $C\in\{1,10\}$, $\epsilon=0.05$ and scale gamma; GP RBF plus white-noise kernel with normalized response; forest two hundred trees, depth two and minimum leaf size two. Scaler--estimator pipelines are fitted inside folds; the forest uses original covariates.

\subsection{Selection, Calibration and Evaluation}
Four forward cross-validation (CV) folds validate 8, 10, 13 and 15 July from strictly earlier training dates: five and two, seven and two, nine and two, and eleven and one fitting/validation conditions, respectively. Mean absolute error (MAE) over seven validation conditions selects each family's candidate, then the overall family. Models are refitted on all twelve training conditions.

For forward residuals $e_i=F_i-\widehat F_i^{\rm forward}$, $i=1,\ldots,m$, $m=7$, let $\bar e$ be their mean and $s_e$ their sample SD. Equation~\eqref{eq:interval} gives the bias-corrected point prediction and nominal $100(1-\alpha)$\% prediction interval (PI):
\begin{equation}
 \widehat F_b=\widehat F_b^{\rm raw}+\bar e,\qquad
 [L_b,U_b]=\widehat F_b\pm t_{m-1,1-\alpha/2}s_e\sqrt{1+1/m}.
\label{eq:interval}
\end{equation}
$t_{m-1,1-\alpha/2}$ is a Student quantile. The working model assumes independent additive Gaussian errors with stable moments; the factor includes a future error and mean estimation. The two outputs are firmness and $C_b=1-\alpha$, accompanied by bounds: $C_b=0.95$ means a nominal 95\% prediction interval for a condition mean. Candidate selection and calibration share the forward errors. Empirical coverage and width characterize the resulting intervals.

For five test conditions and $r_b=\widehat F_b-F_b$, MAE is $n^{-1}\sum_b|r_b|$, root mean squared error (RMSE) is $\sqrt{n^{-1}\sum_b r_b^2}$, bias is $n^{-1}\sum_b r_b$, and coverage is $n^{-1}\sum_b\ind\{L_b\leq F_b\leq U_b\}$. Subgroup MAEs use two Control and three Treatment conditions. Complete assessment-date clusters are resampled ten thousand times (seed 1729), preserving paired dates \cite{field2007clusterbootstrap}; the MAE percentile interval summarizes the three retained test dates. Paired contrasts are $\Delta_d=F_{T,d}-F_{C,d}$ and $\widehat\Delta_d=\widehat F_{T,d}-\widehat F_{C,d}$ under common context/scenario.

\subsection{Future-Only Scenario Simulation}
Equation~\eqref{eq:simulation} samples unspecified future $X$ using its observed-prefix mean $\mu_X$ and sample SD $s_X$, then adds the calibrated forecast error:
\begin{equation}
 \begin{split}
 X_j^u&=\mu_X+s_XZ_j,\qquad Z_j\sim\mathcal N(0,1),\\
 F_j^u&=f_j+\bar e+s_e\sqrt{1+1/m}\,V_j,\qquad V_j\sim t_{m-1}.
\end{split}
\label{eq:simulation}
\end{equation}
Known setpoints remain fixed; RH outside 0--100\% and temperatures below absolute zero are rejected/redrawn. Unspecified variables are independent normal scenarios. Recorded histories and gaps remain unchanged. Each draw specifies one future environmental scenario for prediction.

The comparison fixes temperature and draws one thousand RH scenarios with seed 1729, shared across models/groups. Final-prefix moments are $\mu_T=10.4003^{\circ}$C, $s_T=7.5541^{\circ}$C, $\mu_{RH}=69.5714\%$, $s_{RH}=10.0918$ percentage points. For raw prediction $f_j$, the point is the mean of $f_j+\bar e$. Their percentiles describe scenario variation; percentiles of $F_j^u$ add the training-calibrated error distribution to form a nominal 95\% mixture interval. Saved parameters and draws document the simulated future conditions, with fitted model weights held fixed.

%% file: sections/results.tex
\section{Results}\label{sec:results}
Training-only validation selects OLS, with forward MAE 0.1209~kg, test MAE 0.1373~kg and RMSE 0.1606~kg (Table~\ref{tab:performance}). Ridge gives the lowest observed test MAE, 0.1166~kg; the mean reference gives 0.1238~kg. Thus ridge's observed improvement over the constant reference is 0.0072~kg. OLS follows the declared pre-test selection rule; ridge's ranking describes the retained test conditions. GRU and LSTM give MAE 0.1430/0.1636~kg and RMSE 0.1597/0.1857~kg.

\input{evidence/performance_table}
\FloatBarrier

The 95\% assessment-date bootstrap MAE intervals are 0.0713--0.2176~kg for ridge, 0.1131--0.2228~kg for OLS, 0.1064--0.2429~kg for GRU and 0.1371--0.2565~kg for LSTM.

All ten nominal 95\% prediction intervals cover all five test means; mean widths are 0.570--0.861~kg. Widths for ridge, OLS, GRU and LSTM are 0.585, 0.821, 0.858 and 0.861~kg, respectively. Coverage and interval width describe the uncertainty in the condition-mean predictions.

\begin{figure}[H]\centering
\includegraphics[width=\textwidth]{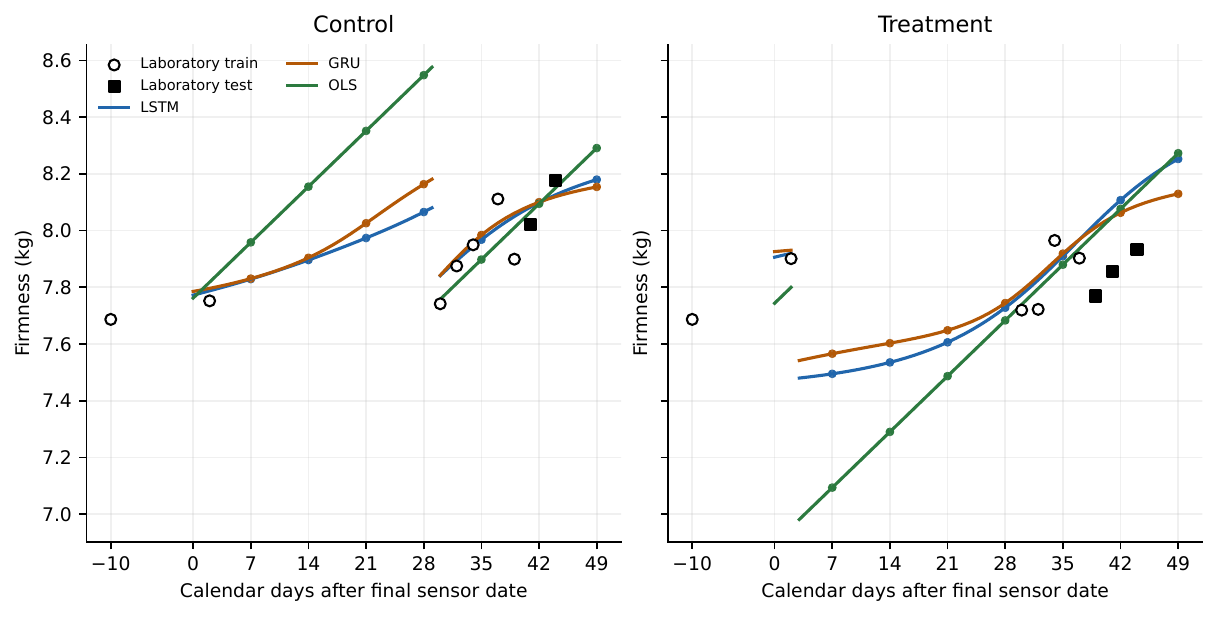}
\caption{Conditional LSTM, GRU and training-selected OLS forecasts at target-stage temperature and median prefix RH. Open circles and filled squares are measured training and test means; coloured curve markers are weekly model predictions. Separate segments indicate changes in specified temperature.}
\label{fig:trajectories}
\end{figure}

Figure~\ref{fig:trajectories} compares the conditional forecasts with laboratory condition means. Open circles and filled squares are measured training and test means; coloured curve markers are model predictions at seven-day intervals. The low early Treatment predictions reflect the specified scenario transition: OLS changes from 7.800~kg at day 2 ($-0.5^{\circ}$C) to 6.982~kg at day 3 ($20^{\circ}$C). This step reflects the fitted model's response to the specified temperature change. The $20^{\circ}$C training targets occur at horizons 30--39 days, so earlier warm-scenario predictions extend beyond that joint input coverage. Treatment laboratory means of 7.722, 7.965 and 7.903~kg on 8, 10 and 13 July describe different fruit samples at each assessment. Their variation quantifies differences between assessment samples.

\FloatBarrier

\subsection{Groups, Paired Contrasts and Horizons}
\begin{figure}[H]\centering
\includegraphics[width=0.85\textwidth]{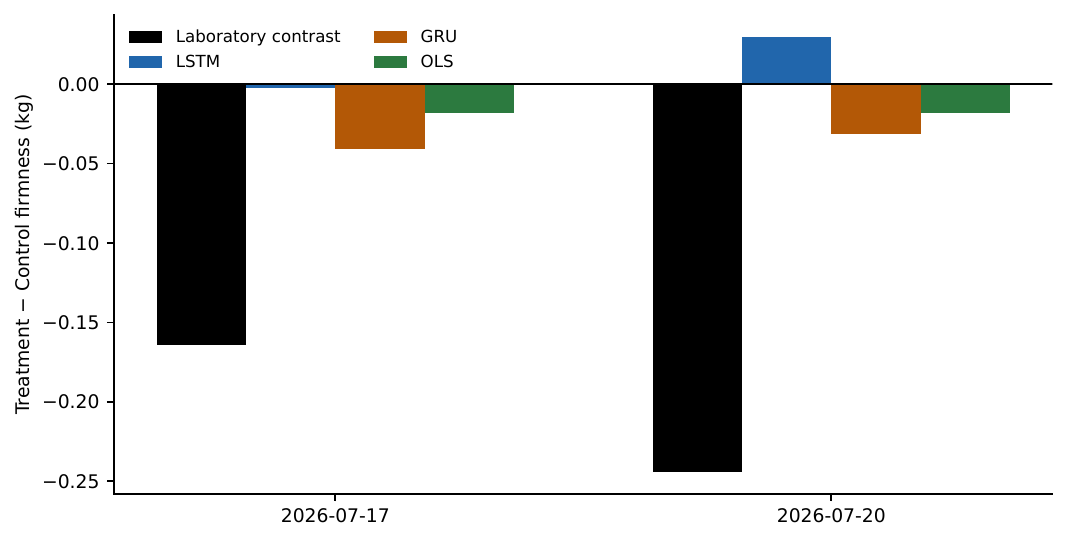}
\caption{Comparison of laboratory, LSTM, GRU and training-selected OLS Treatment-minus-Control firmness on the fully held-out paired dates. Predictions use the same room history and retail scenario.}
\label{fig:contrasts}
\end{figure}

Control/Treatment MAEs are 0.0571/0.2346~kg for LSTM, 0.0629/0.1964~kg for GRU, 0.0362/0.2047~kg for OLS and 0.0859/0.1370~kg for ridge. The paired laboratory contrasts are $-0.1645$~kg on 17 July and $-0.2444$~kg on 20 July. GRU predicts $-0.0408/-0.0317$~kg, reproducing the negative sign on both dates; LSTM predicts $-0.0024/0.0297$~kg. OLS and ridge predict $-0.0182$ and $-0.0219$~kg on each date (Fig.~\ref{fig:contrasts}).

At 39 days, the single Treatment test errors are 0.2429~kg (GRU) and 0.2565~kg (LSTM). Two-condition MAEs at 41 days are 0.1296/0.1437~kg and at 44 days 0.1064/0.1371~kg. Seven- and fourteen-day outputs provide additional scenario predictions; empirical scoring uses the measured 39-, 41- and 44-day horizons.

\subsection{Future RH Scenarios}
With one thousand simulated future-RH scenarios, GRU and LSTM MAEs are 0.1415 and 0.1540~kg. Their nominal 95\% mixture intervals cover all five means with widths 0.926 and 0.881~kg. OLS and ridge MAEs are 0.1358 and 0.1161~kg; SVR gives the lowest observed scenario-comparison MAE, 0.1128~kg. These scenario evaluations retain fitted weights and OLS's original training selection.

\subsection{Matched Input-Block Ablations}\label{sec:ablation}
Table~\ref{tab:ablation} removes history, horizon or future temperature/RH
for OLS, ridge, LSTM and GRU, retaining the selected settings, the split of twelve training and five test conditions,
and four forward folds. Each variant refits training-only preprocessing and
seven-error calibration. History removal zeros seven summaries or uses one
zero recurrent bin, removing values, masks, gaps and sequence length. Other
removals zero the corresponding coordinates; origin age and protocol remain.
Full-input reruns reproduce saved predictions within $2\times10^{-6}$~kg.

\input{evidence/ablation_table}

Removing history leaves OLS unchanged and alters ridge, LSTM and GRU MAE by
+0.0016, $-0.0007$ and +0.0044~kg. Removing horizon lowers all four test MAEs;
LSTM and GRU give 0.0931 and 0.0894~kg. The results describe input sensitivity
within the retained experiment; the original OLS selection is preserved.

%% file: evidence/performance_table.tex
\begin{table}[H]\centering
\caption{Shared-room comparison: errors and interval widths in kg.}
\label{tab:performance}
\begin{tabular}{lrrrr}\toprule
Model & CV MAE & Test MAE & RMSE & PI width\\\midrule
Ridge & 0.1292 & 0.1166 & 0.1380 & 0.585 \\
Mean & 0.1379 & 0.1238 & 0.1431 & 0.570 \\
PLS & 0.1265 & 0.1239 & 0.1431 & 0.582 \\
Elastic net & 0.1371 & 0.1245 & 0.1436 & 0.573 \\
GP & 0.1405 & 0.1282 & 0.1464 & 0.676 \\
OLS* & 0.1209 & 0.1373 & 0.1606 & 0.821 \\
GRU & 0.1320 & 0.1430 & 0.1597 & 0.858 \\
Forest & 0.1210 & 0.1441 & 0.1647 & 0.639 \\
SVR & 0.1219 & 0.1470 & 0.1711 & 0.763 \\
LSTM & 0.1303 & 0.1636 & 0.1857 & 0.861 \\
\bottomrule\end{tabular}
\par\smallskip\footnotesize *Training-selected. All nominal 95\% intervals cover 5/5 test means. CV: cross-validation; MAE: mean absolute error; RMSE: root mean squared error; PI: prediction interval. CV scores raw predictions; test scores include the training-residual correction.
\end{table}

%% file: evidence/ablation_table.tex
\begin{table}[H]\centering
\caption{Matched input-block ablations: test MAE in kg.}
\label{tab:ablation}
\begin{tabular}{lrrrr}\toprule
Model & Full & No history & No horizon & No future T/RH\\\midrule
OLS & 0.1373 & 0.1373 & 0.1061 & 0.1205 \\
Ridge & 0.1166 & 0.1182 & 0.1138 & 0.1161 \\
LSTM & 0.1636 & 0.1629 & 0.0931 & 0.1103 \\
GRU & 0.1430 & 0.1474 & 0.0894 & 0.1227 \\
\bottomrule\end{tabular}
\end{table}

%% file: sections/discussion.tex
\FloatBarrier
\section{Discussion}
Ridge gives the lowest observed test MAE, OLS remains training-selected, and GRU has lower error than LSTM in this run. The strong mean reference supports retaining simple comparators when condition diversity and response range are limited.

Both recurrent models process ordered observations, masks and gaps. With two distinct prefixes and one common post-arrival prefix, most condition variation enters through horizon, target-stage scenario and protocol. The matched ablations in Section~\ref{sec:ablation} quantify sensitivity to each input block within this setting. The shared 15 July boundary and later fully held-out pairs define the temporal-transfer setting.

Aggregate error and protocol-contrast agreement describe different properties. Ridge's contrast magnitudes are 86.7\%/91.1\% below measured differences on 17/20 July, despite its lowest overall MAE. GRU underestimates them by 75.2\%/87.0\%; LSTM reverses sign on 20 July. Paired training differences span $-0.2086$ to $0.1488$~kg. Protocol responsiveness therefore requires assessing direction and magnitude alongside point errors.

Laboratory condition means describe cross-sectional samples, including observed increases at some dates. Date trends retain this statistical meaning; group contrasts describe protocol-labelled association under common context. Future-RH moments characterize the retained archive. Executed operations were door open/fan off, 10 June 08:00--15:00 (7~h); fan off/room closed, 15 June 11:00--17:00 (6~h); and final off interval, 18 June 13:00--19 June 07:00 (18~h). Sensor history ends 6 June; the programme records controller settings rather than measured temperatures.

Prediction intervals target condition-mean firmness under the stated error model. Paired-date errors may be dependent, moments may change across stages, and selection/calibration reuse seven forward errors. Empirical coverage and width characterize the nominal intervals; independent calibration dates would support coverage-stability assessment.

The software separately implements acceptability probability. For first loss time $T_A$, observed prefix $H_t$, future scenario $U_h$ and daily conditional loss hazard $q_{t,j}$, Equation~\eqref{eq:survival} defines its separate target:
\begin{equation}
 p_t(h)=P(T_A>t+h\mid T_A>t,H_t,U_h)
       =\prod_{j=1}^{h}(1-q_{t,j}).
\label{eq:survival}
\end{equation}
Confirmed acceptability extends through the source's retail day twelve; the study ends before an observed first-loss event. These empirical results evaluate firmness. Endpoint-labelled follow-up supplies the next step for probability calibration; nominal interval confidence $C_b$ retains its separate definition.

Executable preparation, fitting, prediction and simulation scripts retain source hashes, condition membership, origins, folds, scalers, settings and saved weights. Predictions include firmness, interval confidence and bounds. Retained snapshots reproduce the tables and figures.

Broader validation across named apple varieties, independent batches and environments is future work. The study concluded on 20 July 2026. New trials require coordination with the partner packhouse's harvesting and storage window. Batch-level evaluation would assess transfer beyond the present condition-level comparison \cite[Sections~3.1--3.2]{zhang2026dynamic}.

\section{Conclusion}
The workflow integrates recorded sensor histories, requested forecast horizons and specified future conditions into an executable condition-level firmness comparison. Training-only validation selects OLS (test MAE 0.1373~kg), while ridge gives the lowest observed test MAE (0.1166~kg); GRU and LSTM yield 0.1430 and 0.1636~kg. All ten nominal 95\% intervals cover the five test means. Broader linked histories and biological follow-up extend the evaluation toward independent-batch transfer and acceptability prediction.